\documentclass[10pt,journal]{IEEEtran}
\usepackage{iftex}
\ifPDFTeX
  \usepackage[T1]{fontenc}
\else
  \usepackage{fontspec}
\fi
\usepackage{amsmath,amssymb,amsthm,booktabs,graphicx,microtype}
\usepackage{cite}
\usepackage[hidelinks]{hyperref}
\hypersetup{pdfauthor={Hao Tan, Wenwen Jiang, Zekai Zuo}}
\newtheorem{theorem}{Theorem}
\newtheorem{lemma}{Lemma}
\newtheorem*{readout}{Corollary (two-copy readout)}
\newtheorem*{certificate}{Finite-array trapping criterion}
\newcommand{\E}{\mathbb E}
\newcommand{\Prob}{\mathbb P}
\newcommand{\R}{\mathbb R}
\newcommand{\dist}{\mathbin{\triangle}}
\newcommand{\pos}[1]{(#1)_+}
\newcommand{\ip}[2]{\langle #1,#2\rangle}
\newcommand{\ep}{o_{\mathbb P}(1)}
\newcommand{\op}{\mathrm{op}}
\newcommand{\barPhi}{\overline\Phi}
\hypersetup{pdftitle={Silent Recall Errors Under Cue Rewiring in Redundant Modular Associative Memories},pdfsubject={Associative memory and recurrent neural networks}}
\graphicspath{{figures/}}
\usepackage{flushend}
\begin{document}

\title{Silent Recall Errors Under Cue Rewiring in Redundant Modular Associative Memories}
\author{Hao Tan, Wenwen Jiang, and Zekai Zuo\thanks{Hao Tan (corresponding author) is with The Hong Kong University of Science and Technology (Guangzhou), Guangzhou, China (e-mail: htan233@connect.hkust-gz.edu.cn). Wenwen Jiang and Zekai Zuo are with Guangdong University of Technology, Guangzhou, China.}}
\markboth{Preprint}{Tan et al.: Silent Recall Errors Under Cue Rewiring}
\maketitle
\begin{abstract}
A bitwise comparator misses a recall error when both copies of an associative memory return the same wrong bit. We study how cue rewiring shifts these silent errors in two modular binary Hebbian arrays storing the same random pattern pairs under a shared clamped cue, with fixed fan-in and identical recurrent weights. In the thermodynamic limit followed by the weak cue-load limit, we prove that a local cue field identifies terminal defects with a mismatch count negligible relative to the defect count. The estimate covers ground states at any fixed positive cue gain, all one-flip stable states above unit gain, and endpoints of fair asynchronous relaxation from a competing memory below unit gain. The H\"usler--Reiss Gaussian tail law then gives the limiting shared defect fraction in terms of the scaled retrieval margin and the ratio of cue inputs replaced per row to the number of nontarget patterns. By strict convexity, the leading silent-error rate on the target branch is minimal at fixed mean budget precisely when all row classes have the same limiting replacement ratio. In million-site simulations, 24 replacements per row gave 5.56 silent errors per million sites, compared with 9.85 for 96 in every fourth row. When both copies stay near the competing memory, the flag rate vanishes while the fraction of all bits silently wrong approaches one half. We verified the three main theorems and both comparator identities in Lean~4.
\end{abstract}

\section{Introduction}
\begin{figure*}[!t]\centering
\includegraphics[width=.88\textwidth]{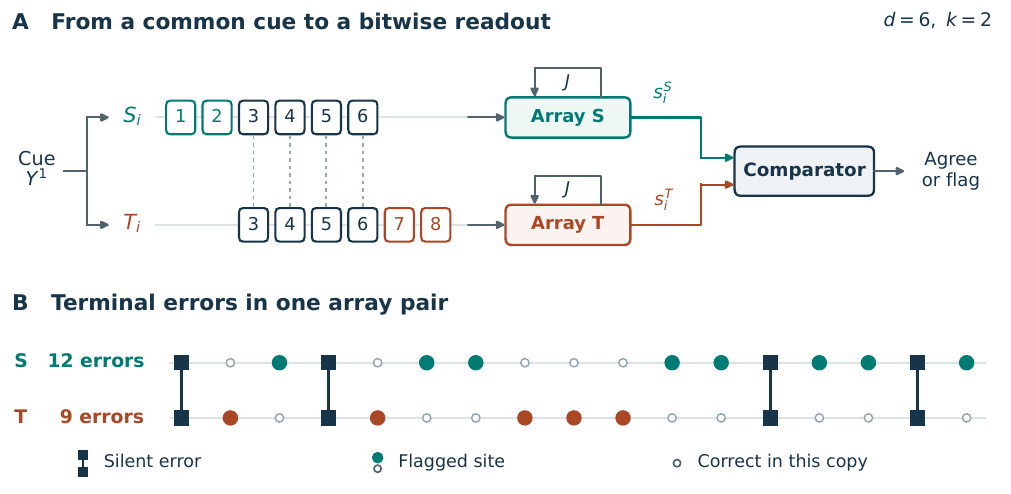}
\caption{Changing the cue while preserving the recurrent memory. (A) The six-source menus $S_i,T_i$ for cue $Y^1$ share four inputs. Both arrays relax with the same recurrent weights $J$. The comparator flags unequal terminal bits at site $i$. (B) Terminal errors in one simulated pair with $n=2^{20}$ sites per module, $P=24$, $d=320$, $k=24$ and $g=8$. Each column is a site where at least one copy errs, in order of site index. Linked squares mark a silent error. A flag pairs the erroneous bit (filled circle) with the correct bit (open circle).}\label{fig:wiring}
\end{figure*}

A redundant associative memory can check a recall by comparing two copies bit by bit. In the million-site recall in Fig.~\ref{fig:wiring}B, two arrays store the same patterns and make 12 and 9 errors, respectively. Four sites appear on both lists. A bitwise comparator flags the 13 sites where just one array is wrong, whereas the four common errors pass undetected. Knowing the recall accuracy of each array leaves the number of silent errors undetermined.

Recurrent feedback in a Hebbian network can restore a stored pattern from a corrupted initial state \cite{hopfield1982neural,komlos1988convergence,bovier1997retrieval}. Below capacity, the teaching signal and the recurrent input can carry much of the same information about a neuron's response during learning \cite{blumel2026redundancy}. During recall in a modular network, a cue from one population can request a new pattern while the receiving population still sustains the old one \cite{coolen1996feed,dubreuil2016storing}. In hippocampal CA3 slices, Jackson paired stimuli at two sites and found that subsequent stimulation at just one site evoked a closer match to the two-site response \cite{jackson2013recall}. Recordings and optogenetic experiments in behaving mice linked CA3 place-field activity to plasticity at recurrent synapses, while updates to that activity as the animal moved required entorhinal input \cite{li2024mechanisms}.

In hardware, designers can set the recurrent weights and choose the cue routes separately. Manycore processors route signals between cores \cite{davies2018loihi}, and memristive arrays can retrieve patterns from programmed recurrent weights \cite{hu2015associative,he2026hardware}. The choice of coupling can itself change the dynamics, both in models of Hopfield populations linked by memristive synapses \cite{zhang2024bionic} and in an FPGA implementation with two coupling pathways \cite{wu2026multi}. To isolate the effect of routing within a retrieval branch, we hold each recurrent weight and each row's fan-in fixed across the two copies and change which sources deliver the cue.

The binary output spins relax one at a time, and a single flip can change the feedback throughout the array. The local-field variance at a stored pattern therefore gives little control over which sites will be wrong after relaxation. In Sec.~\ref{sec:loc} we bound the number of sites where the cue prediction and the terminal state disagree on the scale of the defect count itself. That estimate lets us calculate the fraction of common defects in Sec.~\ref{sec:routing} from the joint tail of the two cue fields. Its Gaussian kernel is the H\"usler--Reiss law \cite{husler1989maxima}. The argument of that kernel depends on how many inputs are replaced per stored association, so a finite fraction of the errors can move even when the copies share almost every cue line. Since the shared-error fraction falls most steeply in rows with the fewest replacements, dividing a fixed budget equally among rows minimizes the leading silent-error rate on the target branch. If both copies remain near a competing memory, however, they agree on nearly every bit even as approximately half their outputs are silently wrong. In Sec.~\ref{sec:num} we record which memory each array reaches before testing the site predictions and counting the flags at equal wiring cost.

\section{Model and retrieval branches}\label{sec:model}
We model two Hebbian populations, one that supplies a cue and one that retrieves its stored associate. Related models use interpopulation couplings to associate patterns across three layers \cite{agliari2025generalized} or to separate the components of a mixed cue \cite{agliari2025networks}. Here the two populations store $P$ paired patterns in matrices $Y,X\in\{-1,1\}^{n\times P}$ whose entries are independent unbiased signs. Clamping the input to $Y^1$ requests $X^1$ at the output. Each output $i$ receives the cue from a set $S_i$ of $d$ distinct sources chosen independently of the stored patterns. Different outputs may draw on the same sources, up to and including the case where all their input sets coincide. On each selected input the Hebbian weight is $W^{\rm in}_{ij}=d^{-1}\sum_{\mu=1}^P X_{i\mu}Y_{j\mu}$. Applying the clamped cue gives $h_i^S=\sum_{j\in S_i}W^{\rm in}_{ij}Y_{j1}$. With dense feedback $J$ and cue gain $g>0$, the field and energy are
\begin{equation}\label{eq:model}
\begin{alignedat}{2}
 h_i^S &= \sum_{\mu=1}^{P}X_{i\mu}\,\frac1d\sum_{j\in S_i}Y_{j1}Y_{j\mu},
 &\quad J &=XX^\top/n, \\
 H_S(s)&=-\tfrac12 s^\top J s-g\,(h^S)^\top s,
 &s&\in\{-1,1\}^n .
\end{alignedat}
\end{equation}
A single-site update aligns $s_i$ with $(Js)_i-J_{ii}s_i+g h_i^S$ and leaves it unchanged on a tie. Because each flip strictly lowers the energy on a finite state space, only finitely many flips can occur. A fair schedule visits each site infinitely often if continued, so the configuration after the last flip must be one-flip stable. We form the second copy by replacing $S_i$ with $T_i$ in the cue term of Eq.~\eqref{eq:model}. Each reassigned source carries its own Hebbian weight, while $X$, $Y$ and the entire recurrent matrix $J$ are common to both copies.

External drive can select a stored pattern or induce a transition between attractors \cite{sobral2006parallel,betteti2025input}. Which memories are accessible can also depend on gates that select active neurons or synapses \cite{podlaski2025high}. Here we keep the cue fixed throughout a trial and ask which memory the array reaches when $Y^1$ is applied. We count defects relative to a reference pattern $z$, with $F(s,z)=\{i:s_i\ne z_i\}$. On the target branch $z=X^1$, so each defect is a recall error. On the rival branch the array holds $X^2$ when the new cue arrives. We count departures from $z=X^2$ on this branch, while the requested pattern $X^1$ defines readout errors on both branches. For two defect sets relative to a common $z$, we use
\begin{equation}
 D(F_S,F_T)=\frac{2|F_S\cap F_T|}{|F_S|+|F_T|}. \label{eq:dice}
\end{equation}
We set $D=1$ when both sets are empty. By Theorem~\ref{th:sites}, the probability of this event vanishes in the ordered limits below.

The cue averages over $d$ inputs, while the recurrent field at a stored pattern averages over $n$ sites. When $d$ grows more slowly than $n$, the cue supplies the larger crosstalk variance at fixed gain (Eq.~\eqref{eq:ratio}). For each fixed $\alpha>0$ we first take $n,d\to\infty$ with $d/n\to0$ and $(P-1)/d\to\alpha$. We then let $\alpha\downarrow0$. We write $Z\to_*z_0$ when $\lim_{\alpha\downarrow0}\limsup_{n\to\infty}\Prob(|Z-z_0|>\epsilon)=0$ for every $\epsilon>0$. Taking the large-array limit at fixed load lets an extensive number of sites sample the cue-field tail before its probability tends to zero with $\alpha$.

\subsection{Local margins at the two memories}
At the target, the product $X_{i1}h_i^S$ contains a unit signal from the clamped pattern. Conditional on the output row, the other $d(P-1)$ terms are independent unbiased signs divided by $d$. At the rival, the signal is $X_{i2}X_{i1}$, so half the rows on average receive a cue opposed to the reference spin. If the recurrent field were exactly $z$, the mean aligned margin would be $1+g$ at the target and either $1-g$ or $1+g$ at the rival. Each margin has cue-noise variance $g^2(P-1)/d$ conditional on its signal sign. When the cue opposes a rival spin, its mean contribution $-g$ cancels the leading recurrent contribution $+1$ at unit gain. For fixed $0<g<1$ the mean margin $1-g$ remains positive, and a trajectory started at the rival can stay near it. For fixed $g>1$ this margin is negative. The energy estimates in Sec.~\ref{sec:confinement} place every one-flip stable state near the target at sufficiently small load, whereas for ground states the same localization holds at any fixed $g>0$ in the weak-load limit. Table~\ref{tab:families} gives the smallest mean margin divided by $g$ for each family, so $b/\sqrt\alpha$ is the distance to a sign change in units of the cue-noise standard deviation.
\begin{table}[!t]\centering\small
\caption{Retrieval branches and scaled margins for a cue requesting $X^1$ at fixed gain $g$.}\label{tab:families}
\setlength{\tabcolsep}{2pt}
\begin{tabular*}{\columnwidth}{@{\extracolsep{\fill}}lcc@{}}\toprule
State family & Memory $z$ & Margin $b$\\\midrule
All ground states, $g>0$ & $X^1$ & $b_+=(1+g)/g$\\
All one-flip stable states, $g>1$ & $X^1$ & $b_+$\\
All fair endpoints from $X^2$, $0<g<1$ & $X^2$ & $b_-=(1-g)/g$\\\bottomrule
\end{tabular*}
\end{table}

Let $\Phi$ denote the standard normal distribution function and $\barPhi=1-\Phi$. The reference defect densities are
\begin{equation}
 \begin{aligned}q_+&=\barPhi(b_+/\sqrt\alpha),\\
 q_-&=\tfrac12\{\barPhi(b_-/\sqrt\alpha)+\barPhi(b_+/\sqrt\alpha)\}.\end{aligned} \label{eq:errors}
\end{equation}
The two tails in $q_-$ come from rival spins that disagree and agree, respectively, with the target. For a trajectory we compare these reference densities with the defect density after the last energy-lowering flip.

We compare crosstalk at the stored target by aligning both inputs with $X_{i1}$. With self-coupling removed, the recurrent contribution is $R_i=X_{i1}(JX^1)_i-J_{ii}$ and the cue contribution is $C_i=gX_{i1}h_i^S$. Across pattern draws these fields satisfy
\begin{equation}
 \frac{\operatorname{Var}(R_i)}{\operatorname{Var}(C_i)}
 =\frac{d(n-1)}{g^2n^2},\qquad \operatorname{Cov}(R_i,C_i)=0 .
 \label{eq:ratio}
\end{equation}
Conditioning on $X$ fixes $R_i$, while the average of $C_i$ over input patterns remains $g$ for every $X$. Thus the centered cue contributes zero to the covariance. The variance ratio explains why the cue dominates crosstalk at a prescribed target when $d/n\to0$. Once spins flip, the recurrent field is evaluated at a configuration selected by that same disorder.

\section{Localization of terminal defects}\label{sec:loc}
At the reference pattern, the recurrent field is close to $z$. Replacing it by $z$ gives the signed margin $M_i=1+gz_i h_i^S$ and the predicted defect set $L_S(z)=\{i:M_i<0\}$. The trajectory can visit many configurations before it reaches its endpoint. The following estimate is uniform over that choice.

\begin{theorem}[Terminal defect sites]\label{th:sites}
For each family in Sec.~\ref{sec:model}, with its reference density $q$,
\begin{equation}
 \begin{aligned}
 \sup_s\frac{|F(s,z)\dist L_S(z)|}{nq}&\to_*0,\\
 \sup_s\left|\frac{|F(s,z)|}{nq}-1\right|&\to_*0.
 \end{aligned}\label{eq:sites}
\end{equation}
For fixed $0<g<1$ and sufficiently small fixed $\alpha$, with probability tending to one a shell of energy at least $H_S(X^2)+c(g,\alpha)n$, $c(g,\alpha)>0$, separates the rival start from the ball of radius $n/8$ about the target. For fixed $g>1$ and any fixed fractional tolerance $\epsilon>0$, sufficiently small fixed $\alpha$ places all stable states within $\epsilon n$ sites of the target with probability tending to one.
\end{theorem}

\subsection{The energy cost of leaving a memory}\label{sec:confinement}
Two states with disjoint sets of $nq$ defects agree equally well with the reference pattern $z$. To locate the defects, we first bound the fraction $r=|F|/n$ of spins that can depart from $z$, where $F=F(s,z)$, and then estimate the change in feedback due to those departures. Writing $u_i=z_i\mathbf{1}_{\{i\in F\}}$ gives $s=z-2u$. With $v=Jz-z$, expansion of the quadratic energy gives
\begin{equation}
 \frac{H_S(s)-H_S(z)}{2}
 = \sum_{i\in F}M_i+\langle u,v\rangle-u^\top Ju .
 \label{eq:energy}
\end{equation}
The flips incur a cost at the reference field, given by the margin sum, and recover energy through the quadratic interaction $u^\top Ju$. For a ground state the left side is nonpositive. For a one-flip stable state, substitute $s=z-2u$ into $s_i[(Js)_i+g h_i^S]\ge J_{ii}=P/n$. On $F$ we have $s_i=-z_i$, so summing over these sites and dropping the nonpositive term $-|F|P/n$ on the right gives
\begin{equation}
 \sum_{i\in F}M_i+\langle u,v\rangle\le 2u^\top Ju .
 \label{eq:fixed}
\end{equation}

To see where the two gain conditions enter, first use $\|u\|^2=|F|$ and $\|J\|_{\op}=1+o_{\mathbb P}(1)$ at fixed load (Lemma~\ref{lem:spec} of Appendix~\ref{app:sites}). For a ground state, substitution in Eq.~\eqref{eq:energy} bounds the margin sum by $(1+o_{\mathbb P}(1))|F|-\langle u,v\rangle$. For a stable state, substituting the same norm estimate in Eq.~\eqref{eq:fixed} gives $(2+o_{\mathbb P}(1))|F|-\langle u,v\rangle$. After normalization by $n$, the residual in either bound is uniform in the flipped set, since $|\langle u,v\rangle|/n\le\sqrt r\,\|v\|/\sqrt n=o_{\mathbb P}(1)$.

On the target branch the mean margin is $1+g$. Because feedback selects $F$ from the same fields, the sites in $F$ may have atypically small margins. To bound their total cost, fix a cutoff $a_0$ and let $T_n(a_0)=n^{-1}\sum_i(a_0-M_i)_+$ be the average shortfall below it across the whole array. Then $\sum_{i\in F}M_i/n\ge a_0 r-T_n(a_0)$ for every $F$. Combining the lower and upper bounds gives
\[
\begin{gathered}
 (a_0-\beta)r\le T_n(a_0)+o_{\mathbb P}(1),\\
 \beta=1\ \text{for a ground state},\\ \beta=2\ \text{in the one-flip stability test}.
\end{gathered}
\]
We choose $\beta<a_0<1+g$ so that the coefficient of $r$ is positive and the cutoff stays a fixed distance below the mean. By Eq.~\eqref{eq:trunc} in Appendix~\ref{app:sites}, the limiting shortfall is exponentially small in $1/\alpha$. The ground-state comparison leaves room for such a cutoff at every fixed $g>0$, whereas the one-flip stability test requires $g>1$. In either case, for some $\gamma_g>0$ and every sufficiently small fixed $\alpha$, the probability tends to one that the entire family lies within $r\le R_\alpha=\exp(-\gamma_g/\alpha)$.

On the rival branch, even spins opposed to the cue have a positive mean margin $1-g$ for $0<g<1$. On a shell of radius $\lfloor R_\alpha n\rfloor$ about $X^2$, the relevant bound is the one for a sparse set of flipped spins. Uniformly on supports of size at most $Rn$,
\begin{equation}
 u^\top Ju\le K(R)\|u\|^2,\qquad K(R)=CR\log(e/R),
 \label{eq:restricted-energy}
\end{equation}
with probability tending to one at each sufficiently small fixed $R$ (Lemma~\ref{lem:spec} of Appendix~\ref{app:sites}). The mutual coupling can recover at most $K(R_\alpha)$ per flipped spin in the normalized energy difference of Eq.~\eqref{eq:energy}. We choose $R_\alpha$ so that the margin shortfall below $(1-g)/2$ is $o(R_\alpha)$ per site. The shell then has energy strictly above the starting energy, by an amount proportional to $n$ at fixed $\alpha$. A one-site trajectory must cross it to leave the ball. The estimates of the shortfall and shell height are given in Appendix~\ref{app:sites}.

\subsection{From confinement to the locations of the errors}\label{sec:agreement}
Confinement bounds the number of spins that differ from $z$. To identify their locations we compare the predicted margin $M_i$ with the full field aligned with the reference spin at site $i$. At a stable state that field equals $M_i+\Delta_i$, where $\Delta_i=z_i[v_i-2(Ju)_i]$. One-flip stability gives $s_i[(Js)_i+g h_i^S]\ge J_{ii}>0$, so the sign of the reference-aligned field tells us whether $s_i=z_i$. If $|M_i|>t$ and $|\Delta_i|\le t$, the sign agrees with that of $M_i$. Outside the band $|M_i|\le t$, a mismatch therefore requires a correction of magnitude greater than $t$. Markov's inequality for a uniformly sampled site bounds the number of such corrections by $t^{-2}\sum_i\Delta_i^2$. Applying $(a+b)^2\le 2a^2+2b^2$ to $v_i-2(Ju)_i$ gives
\begin{equation}
 \begin{aligned}\frac{|F\dist L_S(z)|}{n}
 &\le \frac{1}{n}\#\{i:|M_i|\le t\}
       \\ &\quad +\frac{2\|v\|^2+8\|Ju\|^2}{nt^2}.
 \end{aligned}\label{eq:cover}
\end{equation}
The first term counts sites for which even a small field correction matters. In the second, $J$ is positive semidefinite, so $\|Ju\|^2\le\|J\|_{\op}\,u^\top Ju$. The bound in Eq.~\eqref{eq:restricted-energy} holds for the actual set of flipped sites, even though feedback selects this set from the same disorder that defines $J$.

Narrowing the band reduces the first term at the cost of a larger factor $t^{-2}$ in the second. To make the first term small on the scale of the defects, consider a Gaussian margin with mean $m>0$, variance $g^2\alpha$ and density $p_m$. Its negative tail probability divided by $p_m(0)$ is asymptotic to $g^2\alpha/m$. A band of width $t=o(\alpha)$ about zero therefore has negligible mass compared with that tail, as shown in Appendix~\ref{app:margin-band}. This applies to both positive means on the rival branch at fixed $g<1$. In the second term we need $K(R_\alpha)/t^2$ small, since the feedback bound is proportional to the number of flipped spins. The radius $R_\alpha$ is exponentially small in $1/\alpha$, so the choice $t=\alpha^2$ satisfies both requirements.

Write $\varepsilon_n=|F\dist L_S(z)|/n$ and $\ell_n=|L_S(z)|/n$. At fixed $\alpha$ the empirical margin law gives $\ell_n\to q$ in probability, and the empirical fraction in the band tends to $B_\alpha$, with $B_\alpha=o(q)$ in the outer limit. Since $\|u\|^2=|F|=nr$, the bound on $\|Ju\|^2$ gives $8\|Ju\|^2/(nt^2)\le\kappa_\alpha r$ on the event $\|J\|_{\op}\le2$, with $\kappa_\alpha=16K(R_\alpha)/t^2$. The residual $\|v\|^2/(nt^2)$ vanishes in probability in the inner limit. We still have to control $r$ on the right side for the state reached by the dynamics. Every actual defect either belongs to $L_S(z)$ or contributes to the mismatch, so $r\le\ell_n+\varepsilon_n$. Moving the resulting $\kappa_\alpha\varepsilon_n$ to the left in Eq.~\eqref{eq:cover} yields
\begin{equation}
 (1-\kappa_\alpha)\varepsilon_n
 \le B_\alpha+\kappa_\alpha\ell_n+o_{\mathbb P}(1).
 \label{eq:closure}
\end{equation}
At each fixed $\alpha$, $q$ is positive, so taking the large-array limit first also removes the residual term after division by $q$. When we then reduce $\alpha$, both $B_\alpha/q$ and $\kappa_\alpha$ vanish. This gives $\varepsilon_n/q\to_*0$ even as the defects themselves become exponentially rare.

\section{Rewiring at fixed fan-in}\label{sec:routing}
When a row retains $d-k$ of its $d$ sources, each retained source contributes $P-1$ common signs to the cue noise in the two copies. At the target the signal is the same in both copies, and the fraction of the $d(P-1)$ noise signs they share is $1-k/d$. The same count applies at the rival once we condition on the signal sign $X_{i1}X_{i2}$. If the replaced fraction tends to $\delta_\alpha$ at fixed load, Lemma~\ref{lem:emp} of Appendix~\ref{app:sites} gives a Gaussian noise pair with correlation $\rho_\alpha=1-\delta_\alpha$, even when every output row reads the same input bank within each copy.

\begin{theorem}[Shared defects]\label{th:route}
Assume $k/d\to\delta_\alpha$ in the inner limit and $\delta_\alpha/\alpha\to c\in[0,\infty]$ in the outer limit. Uniformly over pairs of states from the same family in Sec.~\ref{sec:model},
\begin{equation}
 D(F_S,F_T)\to_* f_b(c),\qquad f_b(c)=2\barPhi\!\left(b\sqrt{c/2}\right). \label{eq:law}
\end{equation}
Here $f_b(0)=1$ and $f_b(\infty)=0$.
\end{theorem}
\subsection{Why the memory count sets the rewiring scale}
Replacing each terminal set $F$ by its prediction $L$ changes the intersection count by at most $|F_S\dist L_S|+|F_T\dist L_T|$, which is negligible on the marginal count scale $nq$ by Theorem~\ref{th:sites}. To compute the shared fraction on the target branch, we reverse both noise signs so that a defect corresponds to a standardized fluctuation above $w=b_+/\sqrt\alpha$. The ratio we need is then $\Prob(W>w\mid Z>w)$, where $Z$ and $W$ refer to the two copies. At each rival site the copies share a signal sign and hence a threshold. As $\alpha\downarrow0$, the upper tail at $b_+/\sqrt\alpha$ is exponentially smaller than the one at $b_-/\sqrt\alpha$, so sites where the cue opposes the rival determine the limiting shared fraction.

The scale of a change in that probability follows from the depth of a typical tail event. Given $Z>w$, the excess $Z-w$ is of order $1/w$. More precisely, for $x\ge0$,
\[
 \Prob\{w(Z-w)>x\mid Z>w\}
 =\frac{\barPhi(w+x/w)}{\barPhi(w)}\ \longrightarrow\ e^{-x}.
\]
Write $W=\rho_\alpha Z+\sqrt{1-\rho_\alpha^2}\,V$ with $V$ an independent standard normal. Conditional on $Z=w+x/w$, the scaled excess $w(W-w)$ has limiting mean $x-\tau$ and variance $2\tau$ when $w^2(1-\rho_\alpha)\to\tau\in(0,\infty)$. Averaging over $x$ gives the Gaussian shared-tail law of H\"usler and Reiss \cite{husler1989maxima},
\begin{equation}
 \begin{aligned}\lim\Prob(W>w\mid Z>w)&=
 \int_0^\infty e^{-x}\Phi\!\left(\frac{x-\tau}{\sqrt{2\tau}}\right)\,dx
\\ &=2\barPhi(\sqrt{\tau/2}) .\end{aligned}
 \label{eq:hr}
\end{equation}
A defect typically lies about $1/w$ standard deviations beyond threshold. The independent part of the rewired field has standard deviation $\sqrt{1-\rho^2}$, so its size in units of this tail thickness is $w\sqrt{1-\rho^2}$. At small replaced fractions, $1+\rho$ is close to two and $w^2(1-\rho)$ sets the scale. With $\alpha_n=(P-1)/d$ this product is
\begin{equation}
 \begin{gathered}w_n^2(1-\rho_n)=\frac{b^2}{\alpha_n}\frac{k}{d}=b^2\frac{k}{P-1},\\ w_n=\frac{b}{\sqrt{\alpha_n}},\quad \rho_n=1-\frac{k}{d}.\end{gathered}
 \label{eq:scale}
\end{equation}
Thus $k$ of order $P-1$ moves the rewired field by a typical tail thickness. In the ordered limits, $k/(P-1)$ tending to zero leaves almost all defects in common, whereas a diverging ratio gives a vanishing shared fraction. The endpoint cases and the integral in Eq.~\eqref{eq:hr} are derived in Appendix~\ref{app:route}.

Solving $f_b(c_{1/2})=1/2$ for the scaled replacement budget that retains half the defects gives $c_{1/2}=2[\Phi^{-1}(3/4)]^2/b^2$. At the two gains used for the overlap measurements, this gives $c_{1/2}=0.719$ for target recall at $g=8$ and $3.138$ for departures from the rival at $g=0.65$. The larger predicted budget on the rival branch reflects the smaller mean margin $1-g$ on spins where the cue opposes the rival. Defects at those sites predominate in the weak-load limit.

\subsection{Allocating replacements across rows}

\begin{theorem}[Allocation of a fixed budget]\label{th:allocation}
Partition the rows in advance into finitely many classes with positive limiting fractions $w_j$ summing to one. Let $k_j$ satisfy the two limits in Theorem~\ref{th:route} with finite $c_j$ in class $j$. Then, uniformly within each admissible family,
\begin{equation}
 D(F_S,F_T)\to_*\sum_j w_j f_b(c_j)\ \ge\ f_b\!\left(\sum_jw_j c_j\right).
 \label{eq:budget}
\end{equation}
Equality holds precisely when all $c_j$ coincide.
\end{theorem}

To derive Eq.~\eqref{eq:budget}, restrict the empirical cue law to each class. A class of $w_j n+o(n)$ rows has the same marginal defect density $q$ as the full array, and its joint reference tail contributes the limiting weight $w_j f_b(c_j)$ after normalization by $nq$. Theorem~\ref{th:sites} bounds the total error made in passing from these class counts to the terminal intersection. For $c>0$,
\[
 f'_b(c)=-\frac{b}{2\sqrt{\pi c}}e^{-b^2c/4}.
\]
A lightly rewired row gains more from the next replacement because $|f'_b(c)|$ decreases with $c$. At fixed mean budget, a transfer from heavily to lightly rewired rows therefore reduces the shared fraction. Strict increase of the derivative on $(0,\infty)$ and continuity at zero give strict convexity on $[0,\infty)$, so Jensen's inequality gives the equality condition in Eq.~\eqref{eq:budget}. For example, if only a fraction $p>0$ of the rows receive replacements, each at the same scaled budget $\bar c/p$, the aggregate shared fraction is $(1-p)+p f_b(\bar c/p)$. The $1-p$ term comes from the rows with identical cues in both copies, even though recurrent feedback couples them to the rewired rows.

\begin{readout}\label{cor:readout}
Compare the two settled binary outputs bit by bit against each other, with $y=X^1$ the required output. Let $e$ be their mean bit error rate relative to $y$, and write $D_y$ for Eq.~\eqref{eq:dice} applied to their target error sets. The fraction $U$ of all bits that are wrong and unflagged and the fraction $A$ that trigger a flag obey the finite identities
\begin{equation}
 U=eD_y,\qquad A=2e(1-D_y). \label{eq:readout}
\end{equation}
On the target branch, $U/q_+\to_*\sum_jw_j f_{b_+}(c_j)$ for the allocations of Theorem~\ref{th:allocation}. On the rival branch, $U\to_*1/2$ and $A\to_*0$.
\end{readout}
A site triggers a flag if exactly one copy errs, whereas two errors at the same site give the same wrong bit. The symmetric difference of the target-error sets therefore has size $nA$ and their intersection has size $nU$. For the rival branch, outside the union of the two departure sets the outputs both equal $X^2$. That union has density tending to zero, whereas $X^1$ and $X^2$ differ at a fraction tending to $1/2$. The same comparator that detects isolated target errors can therefore pass an entire competing memory with very few flags.
\section{Finite-array tests}\label{sec:num}
We first determine which memory a finite array retrieves. At low gain we compare the certified ground state with the endpoint reached from the rival, then vary how many cue sources the rows share to see how this choice affects capture (Fig.~\ref{fig:gain} and Table~\ref{tab:finite}). Measuring an intersection of rare errors requires larger arrays. We therefore compare the shared fraction with the rewiring law in million-site arrays (Fig.~\ref{fig:route}), test the predicted site identities across array sizes (Fig.~\ref{fig:sites}), and finally count silent errors at a fixed total number of replacements (Fig.~\ref{fig:allocation}).

For each pattern draw, both arrays store the same patterns and use separately seeded update orders. We count one endpoint of copy $S$ per draw and setting in Figs.~\ref{fig:gain} and~\ref{fig:sites}, whereas for the two-copy overlap we pool the intersection and defect counts across draws before taking the ratio in Eq.~\eqref{eq:dice}. Since output sites can share inputs, we resample whole draws to obtain the 95\% bootstrap intervals and keep layouts from the same draw together for paired differences. The integer update and ground-state checks are given in Appendix~\ref{app:methods}. Appendix~\ref{app:formal} describes the Lean~4 proofs.

\subsection{Ground-state selection and trapping from a rival start}
At the two low-gain settings $(n,d,P,g)=(8192,64,12,0.4)$ and $(32768,128,16,0.5)$, we tested two layouts on each of eight pattern draws per setting. The integer certificate identified the target as the unique ground state in all 32 cases, yet every recorded trajectory started at the rival settled in a stable state more than $0.1n$ sites from the target.

\begin{figure*}[!t]\centering
\includegraphics[width=.72\textwidth]{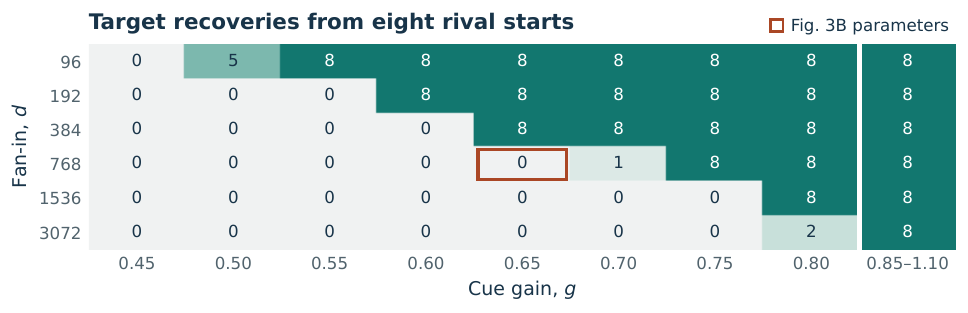}
\caption{Finite-gain crossover for rival initializations. At each fan-in and cue gain the cell counts the pattern draws for which copy $S$ finishes within $0.1n$ sites of the target. The last column combines the six sampled gains from $0.85$ to $1.10$, each of which gave eight recoveries at every fan-in. The outline marks the fan-in and gain used in Fig.~\ref{fig:route}B. All cells use the same eight pattern seeds and sliding input windows, with $n=65{,}536$ and $P=24$.}\label{fig:gain}
\end{figure*}

To see how cue gain affects recovery from the rival at different fan-ins, we fixed $n=65{,}536$ and $P=24$ and scanned the gain in steps of $0.05$. The first sampled gain at which at least four of eight rival starts reached the target neighborhood rose from $0.50$ at $d=96$ to $0.85$ at $d=3072$ (Fig.~\ref{fig:gain}). At the outlined cell, $d=768$ and $g=0.65$, all eight starts stayed outside the target neighborhood. We use this fan-in and gain again for the million-site array in Fig.~\ref{fig:route}B. At fixed $P$ and $0<g<1$, the cue-noise variance falls as $1/d$, so a negative margin at a rival site opposed to the cue requires a larger fluctuation in units of the noise standard deviation. For comparison, Appendix~\ref{sec:bracket} derives sufficient trapping and recovery bounds on either side of unit gain at small load.

\subsection{How shared inputs change the finite-array outcome}
Theorem~\ref{th:sites} allows all rows to read one input bank. At fixed cue load the number of stored patterns grows with $d$, so the noise power of even a single bank concentrates. On a finite array with $P$ fixed, adding rows that read the same bank leaves its pattern-to-pattern fluctuations intact. We isolate this effect at $k=0$ by changing which inputs the rows share within an array. Let $\bar V$ be the cue-noise variance per row, conditional on the input patterns and averaged over rows, with the gain removed. Two menus that share $\ell$ sources have $\binom{\ell}{2}$ common source pairs in their squared noise amplitudes. For one shared bank this gives
\[
 \frac{\operatorname{Var}(\bar V)}{(\E\bar V)^2}
       =\frac{2(1-1/d)}{P-1}.
\]
Splitting the rows equally among $B$ disjoint banks divides the variance by $B$ at the same mean. With a single bank, $P=24$ and $d=128$, the relative standard deviation is $29.4\%$ regardless of the output array size (see Appendix~\ref{sec:finite} for arbitrary menus). In this geometry at $g=0.5$, 18 of 24 arrays reached the exact target from a rival start (Table~\ref{tab:finite}). Using 32 disjoint banks on the same pattern draws reduced that count to one, and with sliding windows none of the 24 reached the exact target. The fully shared arrays that switched had a larger mean $\bar V$ than the six that stayed away, $0.212$ versus $0.128$, with some overlap between the two groups.

\begin{table*}[t]\centering\small
\caption{Finite rival-start test at $n=32768$, $P=24$, $g=0.5$, and $k=0$.}\label{tab:finite}
\begin{tabular}{lrrrr}\toprule
Source menus & $d$ & $(P-1)/d$ & Reached target & Certified trapped\\\midrule
Fully shared & 128 & 0.1797 & 18/24 & 2/24\\
Fully shared & 192 & 0.1198 & 10/24 & 9/24\\
Fully shared & 256 & 0.0898 & 3/24 & 17/24\\
Fully shared & 512 & 0.0449 & 0/24 & 24/24\\
32 disjoint banks & 128 & 0.1797 & 1/24 & 0/24\\
Sliding window per row & 128 & 0.1797 & 0/24 & 0/24\\\bottomrule
\end{tabular}\par\smallskip
\begin{minipage}{.79\textwidth}\footnotesize Each row uses the same 24 pattern realizations. The fourth column counts trajectories of copy $S$ that reached the exact target. The last counts arrays with a positive shell certificate for at least one integer radius $1\le m\le n/8$. For each certified sample the ball excludes the target's $n/10$ neighborhood.\end{minipage}
\end{table*}

A finite-sample energy test distinguishes a trajectory observed once from a trap that holds for every update order. At distance $m$ from the rival, we bound the energy cost using the $m$ smallest aligned fields and the largest possible interaction gain for $m$ flips (Appendix~\ref{sec:finite}). When this lower bound is positive, every descending path from the rival stays inside the shell. At $d=128$ this holds for two of the six fully shared arrays that stayed away from the target. At $d=512$, the test succeeds at $m=1$ for all 24 draws, so the rival itself is already stable.

\subsection{Shared-defect overlap in large arrays}
\begin{figure*}[!t]\centering
\includegraphics[width=.80\textwidth]{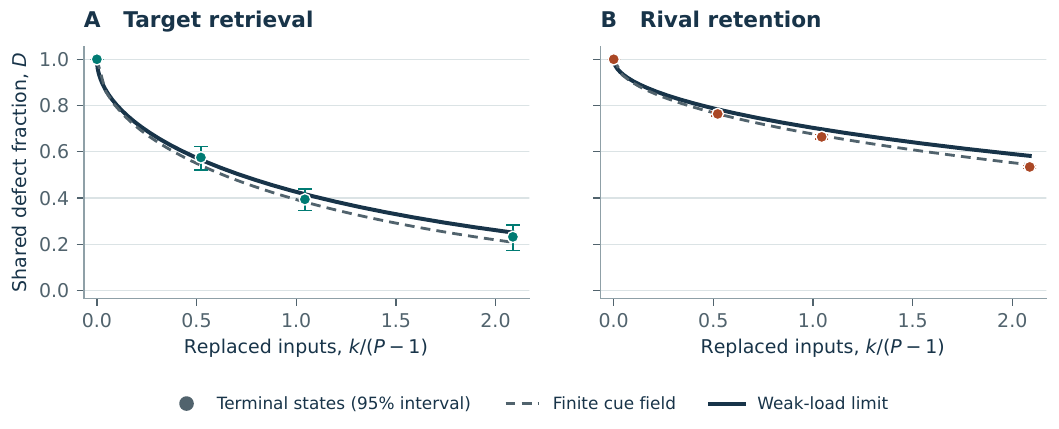}
\caption{Shared defects after asynchronous relaxation. Both panels use $n=2^{20}$, $P=24$, one sliding input window per output, and 12 independent pattern draws from a rival start. (A) At $g=8$, $d=320$, defects are measured relative to the target. (B) At $g=0.65$, $d=768$, they are measured relative to the rival. Circles give pooled terminal overlaps with pointwise 95\% bootstrap intervals at $k=0,12,24,48$. In B each interval is shorter than the diameter of its symbol. The dashed line joins evaluations of Eq.~\eqref{eq:binom}, normalized by its one-row marginal, at each integer $k$ from 0 to 48. The solid line gives the weak-load limit in Eq.~\eqref{eq:law}.}\label{fig:route}
\end{figure*}

We can compute the probability of two negative cue margins in one row before taking either limit. In one row there are $m=d(P-1)$ noise signs in each copy, of which $\ell=(d-k)(P-1)$ are shared. Suppose $r$ of the shared signs are positive. Conditional on $r$ and the signal sign $s_0$, the two remaining positive counts are independent binomials with parameters $(m-\ell,1/2)$. If $T_{s_0}$ is the largest total positive count yielding a negative margin and $B_j$ denotes the $\operatorname{Binomial}(j,1/2)$ cumulative distribution function, the common-defect probability is exactly
\begin{equation}
 p_{\cap}(s_0)
 =\sum_{r=0}^{\ell}2^{-\ell}\binom{\ell}{r}
              B_{m-\ell}(T_{s_0}-r)^2 . \label{eq:binom}
\end{equation}
The one-copy marginal is $B_m(T_{s_0})$. On the rival branch we average the joint and marginal probabilities separately over the two signal signs before taking their ratio. We evaluate this ratio at every integer replacement budget from 0 to 48. Figure~\ref{fig:route} compares the resulting finite reference with the weak-load law and with terminal defects measured at four budgets.

At $k=24$ the target arrays had 186 and 164 errors across the 12 draws, 69 of them common to both copies. Their overlap was $D=0.394$ (95\% interval $0.345$--$0.440$), compared with $0.383$ from the finite reference and $0.416$ from the weak-load curve. On the rival branch the 95\% interval for $D=0.664$ ($0.655$--$0.674$) contains the finite binomial prediction $0.67015$, while the weak-load law gives $0.69732$. Finite thresholds can give appreciable corrections to the H\"usler--Reiss limit \cite{hashorva2016higher}. Keeping the actual load $\alpha=23/768$ and correlation $\rho=1-24/768$ in the bivariate Gaussian tail gives $0.66976$, within $0.0004$ of the binomial prediction. The finite Gaussian threshold accounts for most of the shift from the weak-load limit.

To compare overlaps across memory counts and array sizes at nearly fixed cue load, we used 12 pattern draws per setting at $(P,n)=(8,8192),(16,32768),(32,131072)$. With $d=6P$, the cue load $(P-1)/d$ ranged from $7/48$ to $31/192$. At each of the three budgets $k=P/2,P,2P$, the fraction $k/d$ was fixed across sizes and $k/(P-1)$ varied slightly (from $8/7$ to $32/31$ at $k=P$). In order of increasing $P$, the pooled overlaps at $k=P$ were $0.304$, $0.310$ and $0.342$ for target retrieval ($g=5$) and $0.411$, $0.413$ and $0.418$ for rival retention ($g=0.5$). Across sizes, the spread in overlap was below $0.05$ for every budget on each branch.

\subsection{Accuracy of the predicted defect sites}
Agreement with the overlap in Fig.~\ref{fig:route} leaves the locations of the defects undetermined. For example, applying the same permutation of site labels to both predicted sets preserves their sizes and their intersection, even if it moves every predicted defect away from its actual site. Theorem~\ref{th:sites} makes a stronger prediction for each individual array. We test it by comparing the terminal departures $F_\nu$ with the predicted set $L_\nu$ at the original site labels for each pattern draw $\nu$. The statistic
\begin{equation}
 E=\frac{\sum_\nu |F_\nu\dist L_\nu|}{\sum_\nu |L_\nu|} \label{eq:measured}
\end{equation}
counts both unpredicted departures and predicted departures that fail to occur. The numerator includes departures on draws with no predicted sites and can exceed the pooled prediction count ($E>1$).

\begin{figure*}[!t]\centering
\includegraphics[width=.94\linewidth]{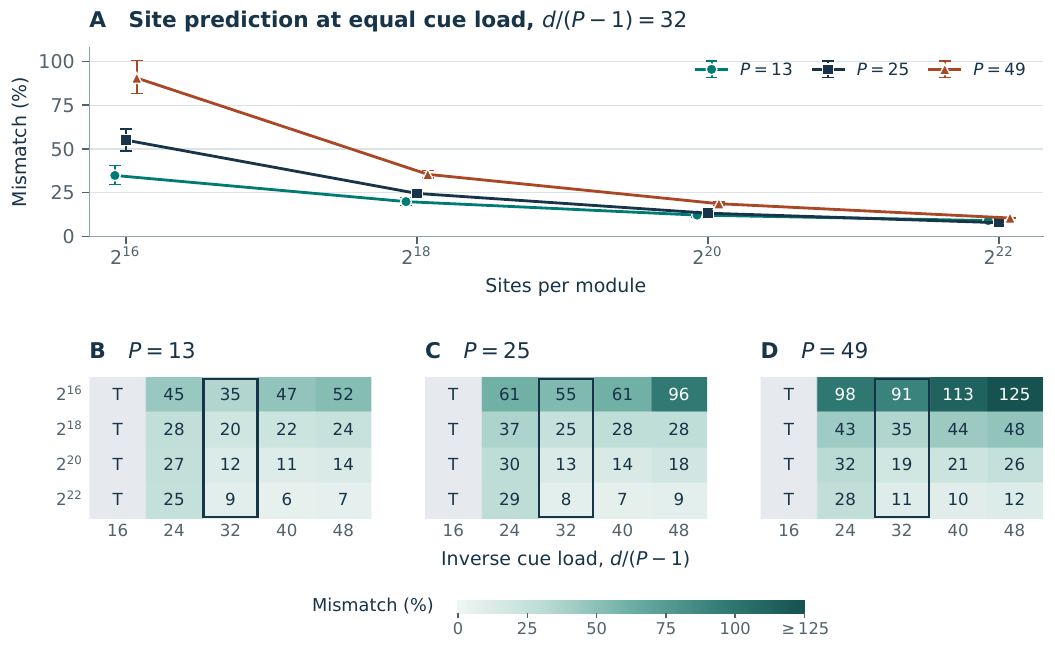}
\caption{Terminal-site prediction from a rival start at $g=0.65$. (A) Mismatches per 100 predicted sites at fixed inverse load $d/(P-1)=32$. The three curves use $(P,d)=(13,384),(25,768),(49,1536)$. At each array size the three series are offset horizontally to separate their pointwise 95\% bootstrap intervals (32 draws per point). (B--D) Each cell pools 32 draws at the indicated $n$, $P$ and inverse load. Outlined columns supply the points in A. The shared color bar gives mismatches per 100 predicted sites. Cell labels round this value to the nearest integer. In the gray cells marked T, copy $S$ finished within $0.1n$ sites of the target on every draw. Their mismatch percentages ranged from $6{,}146\%$ to $6{,}391\%$.}\label{fig:sites}
\end{figure*}

At $d/(P-1)=32$ the mismatch percentage fell with each increase in array size for all three memory counts (Fig.~\ref{fig:sites}A). Between $n=2^{16}$ and $n=2^{22}$, it fell from $34.8\%$ to $9.06\%$ for $P=13$, from $55.0\%$ to $7.86\%$ for $P=25$, and from $90.5\%$ to $10.55\%$ for $P=49$. At the largest size with $P=25$, there were 6,158 mismatches per 78,383 predicted sites (95\% interval $7.47$--$8.24\%$). Across the 32 draws, 5,629 terminal departures lay outside the predicted set and 529 predicted sites ended aligned with the rival, so the terminal count exceeded the prediction by 5,100.

Increasing $d$ at fixed $P$ and $n$ narrows the near-zero tail layer of the Gaussian cue margin as $\alpha=(P-1)/d$ falls (Sec.~\ref{sec:agreement}), while the recurrent field at the stored rival retains variance $(P-1)(n-1)/n^2$ by pattern symmetry (Appendix~\ref{app:stored-noise}). At $P=25$, lowering $\alpha$ from $1/32$ to $1/48$ raised the mismatch percentage by 41.3 percentage points at $n=2^{16}$ (paired 95\% interval 23.1 to 67.1) and by 0.75 points at $n=2^{22}$ (paired 95\% interval $-0.10$ to $1.63$). In the smaller array the mismatch count fell from 655 to 78, while the predicted count fell faster, from 1,190 to 81 sites across 32 draws, three of which had empty predictions at the lower load.

Across the full set of 60 conditions in Fig.~\ref{fig:sites}, the T cells mark a change of retrieval branch. All 384 endpoints of copy $S$ reached the target neighborhood at $\alpha=1/16$, whereas all 1,536 endpoints at the four smaller loads stayed near the rival.

\subsection{Silent errors at equal rewiring cost}
\begin{figure*}[!t]\centering
\includegraphics[width=.76\textwidth]{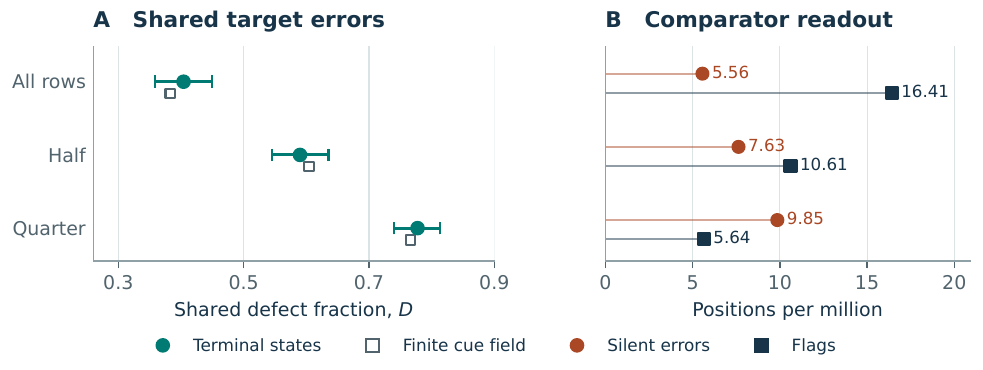}
\caption{Equal total rewiring cost, $n=2^{20}$, $P=24$, $d=320$ and $g=8$. (A) Pooled target-error overlap and pointwise 95\% intervals, together with the finite reference for each allocation. (B) Direct counts per million output positions. Each allocation covers $24\times2^{20}$ positions. Uniform allocation produces the fewest silent errors and the most flags.}\label{fig:allocation}
\end{figure*}

To test whether heavier rewiring in a few rows could compensate for leaving the others untouched, we compared three allocations on the same 24 pattern draws. The budget of $24n$ replacements allowed us to change 24 inputs in every row, 48 in alternate rows, or 96 in every fourth row. The pooled overlap between the two target-error sets rose as the replacements became more concentrated, from $0.404$ with uniform rewiring to $0.590$ and $0.777$ in the two restricted layouts (Fig.~\ref{fig:allocation}A).

Across 25,165,824 positions per layout, the comparator missed 140 target errors with uniform rewiring, 192 with alternate rows and 248 with every fourth row. Distributing the replacements uniformly thus left 4.29 fewer silent errors per million positions than concentrating them in one row out of four (paired 95\% interval 3.22 to 5.40), while the number of flagged positions rose from 5.64 to 16.41 per million (Fig.~\ref{fig:allocation}B).

\section{Discussion}
When both arrays retrieve the target, rewiring changes where their errors fall even as each copy retains the same leading error density $q_+$. The crossover occurs when the number of replacements per row is of order $P-1$. How those replacements are spent matters because a row left untouched still receives the same cue in both copies, whereas the decline in shared errors becomes progressively smaller in rows whose wiring already differs. Spreading the replacements over every row therefore gives the smallest leading silent-error rate, an ordering also seen in the paired counts of Fig.~\ref{fig:allocation}.

Overlap between whole spin configurations, a measure used to study sensitivity to disorder \cite{alava1998chaos}, gives little weight to the movement of rare errors. For two binary outputs that overlap is $1-2A=1-4e(1-D_y)$ by Eq.~\eqref{eq:readout}. On the target branch $e/q_+\to_*1$, so a change of order one in $D_y$ affects the spin overlap only at order $q_+$. Related questions arise when synapses turn over while a memory persists \cite{acker2019stable}, or when storing new associations decorrelates the responses to a repeated cue \cite{devalle2025representational}. In our two arrays the stored associations and recurrent synapses coincide, so any systematic change in the shared fraction under rewiring comes from the choice of cue sources.

The memory that the copies reach matters as much as the distance between their outputs. Activity-dependent gates, for example, can split one memory attractor into a cluster of fixed points \cite{goto2026neuromodulation}. If both copies settle near the rival $X^2$, a disagreement requires at least one copy to depart from that memory at the site in question. The rival differs from the target on roughly half the sites, so the silent-error fraction approaches one half as those departures become rare.

Correlations between stored patterns can contribute cross terms to the cue variance, while for sparse activity the mean margin depends on how the Hebbian weights are centered. The learning rule can also shift the recurrent field, as in the model of Benedetti et al., where overlaps with nontarget memories lower the mean synaptic input \cite{benedetti2026paradoxical}. To test an overlap prediction from the marginal and joint cue tails in these models, we would compare the predicted and terminal defect sites in each copy, as in Fig.~\ref{fig:sites}.

A comparator operating at a fixed delay after cue onset can sample a transient before the array reaches a one-flip stable state. A graded associative memory can retrieve a pattern briefly above its fixed-point capacity \cite{clark2026transient}, and slow synaptic integration can prolong the trace of a past input in a sparse spiking network \cite{klinshov2022rate}. If the comparator waits for the array to settle, the question is which states the dynamics can reach. With symmetric but diluted recurrent coupling, the single-flip energy comparison still applies, and the confinement argument requires a bound such as Eq.~\eqref{eq:restricted-energy} on the sites selected by feedback. An antisymmetric coupling contributes to the update field even though it drops out of the quadratic energy. With simultaneous updates, a single step can carry the state across a Hamming shell without visiting it.

Changing only the fan-in leaves the pattern ensemble and the update rule fixed. If $d/n\to\lambda\in(0,1]$ with $(P-1)/d\to\alpha>0$ in the inner limit, the recurrent and cue variances at the stored target tend to $\lambda\alpha$ and $g^2\alpha$, respectively (Eq.~\eqref{eq:ratio} and Appendix~\ref{app:stored-noise}). Their ratio stays at $\lambda/g^2$ as the load falls. The inner limit also gives $P/n\to\lambda\alpha>0$. A unit vector supported on a single site has $u^\top Ju=J_{ii}=P/n$, so any bound of the form used in Lemma~\ref{lem:spec} of Appendix~\ref{app:sites} must have $K(R)\ge\lambda\alpha$ even as the support fraction $R$ tends to zero at fixed $\alpha$. The copies share the same recurrent fluctuation at the stored target, but their recurrent fields can separate once different spins flip. For $0<\lambda<1$, where each row has access to spare cue sources, does replacing $k\sim c(P-1)$ inputs at fixed $c>0$ still move a finite fraction of the terminal errors?
\section*{Data, code and formal proofs}
The C++ simulator, enumeration code and Lean~4 proofs are available at \url{https://github.com/KawhiQaQ/shared-recall-errors}. The repository includes instructions for reproducing the simulation counts and running the axiom audit. Appendix~\ref{app:formal} states the formal results and their hypotheses.
\onecolumn
\appendices
\numberwithin{equation}{section}
\renewcommand{\theequation}{\Alph{section}.\arabic{equation}}
\section{Proof of terminal-site localization}\label{app:sites}
\subsection{Empirical cue fields with shared source menus}
For the target, $z_i h_i=1+\eta_i$. In a fixed row its noise is distributed exactly as $d^{-1}$ times a sum of $d(P-1)$ independent signs. The products $Y_{j1}Y_{j\mu}$, $\mu\ge2$, are independent unbiased signs across $(j,\mu)$ and conditioning on the output row merely fixes sign multipliers. For two masks, $(d-k)(P-1)$ of the $d(P-1)$ signs are shared, so the two noises have correlation $1-k/d$. For the rival, conditioning on $X_{i1}X_{i2}=\pm1$ gives signal $\pm1$ and the same finite one-row joint noise law. Since different rows can reuse input signs, we condition on $Y$ below to pass from this one-row law to the empirical distribution.

\begin{lemma}\label{lem:emp}
The empirical pair $(z_i h_i^S,z_i h_i^T)$ at fixed $\alpha$ converges weakly in probability to $(m+\sqrt\alpha Z,m+\sqrt\alpha W)$, where $(Z,W)$ is a standard Gaussian pair of correlation $1-\delta_\alpha$. For the target $m=1$, whereas for the rival $m$ is an independent fair sign. The conclusion also holds for continuous tests of at most linear growth and indicators with null boundary under the limiting law.
\end{lemma}
\begin{proof}
Put $a_{i\mu}=d^{-1}\sum_{j\in S_i}Y_{j1}Y_{j\mu}$ and define $a'_{i\mu}$ for $T_i$. For one row the pairs are independent across $\mu\ge2$, with second moments $1/d$, cross moment $(d-k)/d^2$, and fourth moments at most $3/d^2$. Condition on the input bank $Y$ and fix $X_{i1},X_{i2}$. For $\mu\ge3$ the remaining output signs are independent. In a direction $\theta=(\theta_1,\theta_2)$ the conditional characteristic function of their noise sum is $\prod_{\mu=3}^{P}\cos(\theta_1a_{i\mu}+\theta_2a'_{i\mu})$, since the fixed reference sign leaves each cosine unchanged. The omitted $\mu=2$ term is $o_{\mathbb P}(1)$ in each component. The conditional covariance matrix converges in probability to the stated covariance because its entrywise variances are $O(P/d^2)$. The sum of the conditional fourth moments tends to zero in probability by the same bound.

From any subsequence we can extract one on which the moment limits and the vanishing of the omitted term hold almost surely. Along it the cosine expansion and L\'evy's continuity theorem give the same Gaussian noise law for each choice of the two fixed signs, including at perfect correlation. For a bounded continuous test, averaging over the signs and applying dominated convergence gives convergence in mean of the row's conditional expectation given $Y$. Since every subsequence admits this extraction, convergence in mean holds along the original sequence. Identical one-row bounds for every prescribed mask pair give the same conclusion after averaging over rows. Given $Y$, different rows use independent $X_i$, so the variance of the empirical average about its conditional mean is $O(1/n)$. Truncation gives linear growth by the uniform second moments. Approximation from above and below gives the indicator claim.
\end{proof}

\subsection{Cue noise and recurrent noise at a stored pattern}\label{app:stored-noise}
At the stored target $z=X^1$, let $R_i=z_i(Jz)_i-J_{ii}$ and $C_i=g z_i h_i$ be the recurrent and cue contributions to the aligned update field. At finite $n,d,P$ their disorder variances satisfy
\[
 \mathrm{Var}(R_i)=\frac{(P-1)(n-1)}{n^2},\qquad
 \mathrm{Var}(C_i)=\frac{g^2(P-1)}{d}.
\]
Conditional on row $i$ and column 1 of $X$, the centered recurrent field $R_i-(n-1)/n$ is $1/n$ times a sum of $(P-1)(n-1)$ independent unbiased signs. The one-row cue law gives the second variance, and the covariance vanishes because $R_i$ is fixed given $X$ while $\E[C_i\mid X]=g$. If $d/n\to\lambda>0$ at fixed gain, the variance ratio tends to $\lambda/g^2$, so both noise sources contribute at the stored pattern. In the present model $P/n=(d/n)\alpha_n+1/n$ with $\alpha_n=(P-1)/d$. The same number of associations enters both sets of synapses.

\subsection{A recurrent bound uniform over sparse sets}
Agliari et al.\ used the spectrum of the Hebbian coupling matrix to estimate the overlap with a stored pattern after one update \cite{agliari2024spectral}. Over a trajectory, the spins that flip depend on the same pattern matrix that defines $J$, so we need a bound on $u^\top Ju$ that holds simultaneously over all supports of size at most $Rn$.
\begin{lemma}\label{lem:spec}
$\|X^\top X/n-I\|_{\op}=\ep$, $\|J\|_{\op}=1+\ep$ and $\|Jz-z\|/\sqrt n=\ep$ for either reference. For each sufficiently small fixed $R>0$, with probability tending to one, simultaneously for vectors supported on at most $Rn$ sites,
\begin{equation}
 u^\top Ju\le K(R)\|u\|^2,\qquad
 \|Ju\|^2\le\|J\|_{\op}K(R)\|u\|^2
 \label{eq:sparse}
\end{equation}
with $K(R)$ as in Eq.~\eqref{eq:restricted-energy} and an absolute constant $C$.
\end{lemma}
\begin{proof}
For a unit $v\in\R^P$, $U=X_i v$ has $\E e^{tU}\le e^{t^2/2}$ and $\E U^2=1$. Gaussian integration gives $\E e^{U^2/4}\le\sqrt2$. Thus the centered squares have a uniformly bounded exponential moment, and $\Prob(|n^{-1}\sum_i (X_i v)^2-1|>\epsilon)\le2e^{-c n\epsilon^2}$ for $0<\epsilon<1$ by the exponential Markov bound and a second-order expansion of the centered moment generating function. A $1/4$-net of size $9^P$ controls the spectral norm of a symmetric form by twice its maximum absolute value on the net. Since $P=o(n)$ this proves the first assertion, for example with $\epsilon=(P/n)^{1/4}$. Also $Jz-z=X(X^\top X/n-I)e_\mu$.

Fix $m=\lfloor Rn\rfloor$. For each set $F$ of $m$ rows and each net point $v$, independence across rows gives $\Prob(\sum_{i\in F}(X_i v)^2>t)\le 2^{m/2}e^{-t/4}$. A union bound over at most $(en/m)^m$ supports and $9^P$ net points makes the failure probability at most $(en/m)^m 9^P 2^{m/2}e^{-t/4}$. For fixed $R$ this tends to zero at $t=C_0 nR\log(e/R)$ if $C_0$ is large enough, since $P=o(n)$. On the complementary event the net bound gives $\|X_F\|_{\op}^2\le 2t$ for every such $F$. Every smaller support lies in one of these sets, so $u^\top Ju=\|X^\top u\|^2/n\le (2t/n)\|u\|^2$ throughout the stated range. The second bound follows from $J^2\preceq\|J\|_{\op}J$.
\end{proof}

\subsection{Localization and trapping}
Use $F,r,u,v$ as in Sec.~\ref{sec:confinement}. Uniformly in $F$, $|\ip{u}{v}|/n=\ep$. With $m_0=1+g$ for the target and $m_0=1-g$ for the rival, Lemma~\ref{lem:emp} gives, for any fixed $a_0<m_0$,
\begin{align}
 T_n(a_0)&=n^{-1}\sum_i\pos{a_0-M_i}
      \ \xrightarrow{\mathbb P}\ T(a_0),\\
 T(a_0)&\le g\sqrt{\alpha/(2\pi)}
       \exp[-(m_0-a_0)^2/(2g^2\alpha)] .\label{eq:trunc}
\end{align}
The bound follows by integrating the normal density in its lower tail. For every $F$, $\sum_{i\in F} M_i/n\ge a_0r-T_n(a_0)$.

For a ground state referenced to the target, use $H(s)\le H(z)$ and $u^\top Ju/n\le(1+\ep)r$ in Eq.~\eqref{eq:energy}. With $a_0=1+g/2$, this yields $(g/2)r\le T(a_0)+\ep$. For any stable state when $g>1$, use Eq.~\eqref{eq:fixed} with $a_0=2+(g-1)/2$ to obtain $((g-1)/2)r\le T(a_0)+\ep$. Thus in each case for some $\gamma_g>0$ and all sufficiently small fixed $\alpha$, the entire family satisfies $r\le R_\alpha=\exp(-\gamma_g/\alpha)$ with probability tending to one. Constants may be reduced to absorb the prefactors in Eq.~\eqref{eq:trunc}.

For the rival start with $0<g<1$, take $a_0=(1-g)/2$ and $R_\alpha=\exp[-(1-g)^2/(16g^2\alpha)]$. On the shell $|F|=\lfloor R_\alpha n\rfloor$, Eqs.~\eqref{eq:energy} and~\eqref{eq:sparse} give
\[
 [H(s)-H(z)]/(2n)\ge[a_0-K(R_\alpha)]r-T(a_0)+\ep .
\]
As $\alpha\downarrow0$, $K(R_\alpha)=o(1)$ and $T(a_0)=o(R_\alpha)$. For sufficiently small fixed $\alpha$ the shell thus lies at least $n a_0 R_\alpha/2$ above $H(z)$ with probability tending to one. A one-site path from $z$ must visit this shell before leaving the ball. The distance between the two stored patterns divided by $n$ converges to $1/2$, so the shell excludes the target neighborhood, for example its ball of radius $n/8$. 

\subsection{Mass near a vanishing margin}\label{app:margin-band}
It remains to bound $B_\alpha$ in Eq.~\eqref{eq:closure}. For a normal margin of mean $m>0$ and variance $g^2\alpha$, put $w=m/(g\sqrt\alpha)$ and $\delta_w=t/(g\sqrt\alpha)$ with $t=\alpha^2$. The mass in $[-t,t]$ is at most $2\delta_w\,\phi(w-\delta_w)$ for sufficiently small $\alpha$, where $\phi$ is the standard normal density. Its negative tail is asymptotic to $\phi(w)/w$. Their ratio is bounded by $(1+o(1))\,2w\delta_w\exp(w\delta_w-\delta_w^2/2)$, which vanishes since $w\delta_w=O(\alpha)$. Both components of the rival mixture have positive means at fixed $0<g<1$, so $B_\alpha/q\to0$ on that branch as well. At fixed $\alpha$, Lemma~\ref{lem:emp} gives convergence of the empirical band mass to $B_\alpha$, and Lemma~\ref{lem:spec} gives $\|v\|^2/(nt^2)\to0$, both in probability. Neither quantity depends on the state within the chosen family, so their $o_{\mathbb P}(1)$ errors in Eq.~\eqref{eq:closure} are uniform. The defect-count conclusion follows from $\big||F|-|L|\big|\le|F\dist L|$.

\section{Evaluation of the joint cue tail}\label{app:route}
For $\tau\in(0,\infty)$ the conditional Gaussian probability in Sec.~\ref{sec:routing} converges uniformly on bounded intervals of the overshoot $x$. Tightness of the overshoot justifies integration against its limiting exponential law. Integrating by parts in Eq.~\eqref{eq:hr} gives
\[
 \Phi(-\sqrt{\tau/2})+
 \int_0^\infty\frac{\exp[-x-(x-\tau)^2/(4\tau)]}{\sqrt{4\pi\tau}}\,dx .
\]
The identity $x+(x-\tau)^2/(4\tau)=(x+\tau)^2/(4\tau)$ makes the integral equal to $\barPhi(\sqrt{\tau/2})$.

Increasing the correlation raises the probability that both Gaussian variables exceed a fixed threshold. Indeed, integration of $\partial_\rho\phi_\rho(x,y)=\partial_x\partial_y\phi_\rho(x,y)$ over $[w,\infty)^2$ gives the positive derivative $\phi_\rho(w,w)$ for $|\rho|<1$. Continuity covers perfect correlation. Comparison with sequences for which $w^2(1-\rho)$ tends to a finite positive constant, followed by taking that constant to zero or infinity, gives the two endpoint values in Theorem~\ref{th:route}.

Within a prescribed budget class of size $n_j$ in Theorem~\ref{th:allocation}, the argument of Lemma~\ref{lem:emp} gives a conditional variance of $O(1/n_j)$ for the class average of a bounded test function. Since $n_j/n\to w_j>0$, the same empirical limit applies within each class. The sum of the absolute discrepancies between class-restricted terminal and reference intersection counts is bounded by $|F_S\dist L_S|+|F_T\dist L_T|$.

\section{Finite-array calculations}\label{app:methods}
The plots show the recorded counts and analytical curves rendered in Matplotlib.

\subsection{Integer updates and certified ground states}
For a gain $g=a/b_0$ with positive integers $a,b_0$, we can update one spin using only the $P$ running overlaps $X^\top s$. At site $i$, $d h_i$ is a sum of signs by Eq.~\eqref{eq:model}, so the local field has the sign of the integer
\[
 b_0 d\bigl(X_i\cdot (X^\top s)-P s_i\bigr)
       +a n d\, h_i .
\]
We keep $s_i$ on a tie and update the overlaps after each flip, so this integer rule reproduces the asynchronous trajectory exactly for the chosen update order. On 240 small arrays we checked 4,190,208 state energies and 64,290,816 directed flip costs by independent enumeration, which also verified that every simulator endpoint tested was reachable and stable. For larger arrays we reuse each pattern draw across paired layouts and draw independently across seeds. Each draw therefore enters the percentile bootstrap as a unit.

To test sensitivity to the update order, we sampled random input menus and compared shuffled and cyclic schedules. At $n=16{,}384$, $P=k=12$ and $d=64$, the pooled rival overlaps at $g=0.5$ were $0.414$ and $0.413$, respectively. On the same grid the target overlaps at $g=8$ were both $0.342$.

A separate integer certificate tests the ground-state statement at sizes beyond enumeration. For a candidate $s$, let $\lambda_i=s_i[(Js)_i+g h_i]$ and $\Lambda=\operatorname{diag}(\lambda_1,\ldots,\lambda_n)$. With $s$ as the reference, Eq.~\eqref{eq:energy} gives the energy increment $2u^\top(\Lambda-J)u$ for any nonempty set of flipped sites. Positive definiteness of $\Lambda-J$ therefore certifies a unique global minimizer. For $\lambda_i>0$, round $2^{20}/\lambda_i$ up to the integer $U_i$. A sufficient test on the $P$-dimensional pattern space is
\[
 n\,2^{20}I_P-X^\top\operatorname{diag}(U_i)X\succ0 .
\]
Indeed, for $B=\Lambda^{-1/2}X/\sqrt n$, the nonzero eigenvalues of $BB^\top$ and $B^\top B$ coincide, and $2^{-20}U_i\ge1/\lambda_i$. The code checks this using integer diagonal dominance or positive leading minors by fraction-free elimination. If the direct certificate fails, a spin can be fixed to either sign, the certificate applied on each free submatrix with its induced field, and the two exact minimum energies compared. We certified a unique ground state in each of the 48 layouts, directly in 47 cases and after one binary split in the remaining case. Independent enumeration on 60 additional small problems checked the ground-state solver, including 36 cases requiring splits. The two low-gain settings and their rival-start endpoints are reported in Sec.~\ref{sec:num}.

\subsection{Exact joint probability for a finite input menu}
Put $m=(P-1)d$, $\ell=(P-1)(d-k)$. Given a signal sign $s_0$, the number of positive summands in the noise of a row is binomial $(m,1/2)$. The strict inequality $1+g z_i h_i<0$ sets the upper cutoff
\[
 T_{s_0}=\left\lfloor\frac{a(m-s_0d)-b_0d-1}{2a}\right\rfloor.
\]
For $j=0$ the binomial count has all its mass at zero. Substitution of this integer cutoff into Eq.~\eqref{eq:binom} treats a zero margin according to the strict definition of the predicted set. We checked the formula by explicit sign enumeration, including zero replacements, disjoint menus and exact ties.

\section{A finite-load bracket around unit gain}\label{sec:bracket}
A macroscopic tolerance makes the dynamical threshold statement quantitative. Call a terminal state corrected if its fractional target distance is at most $1/10$. For sufficiently small $\alpha$, at each fixed gain in the following respective ranges, with probability tending to one in the first limit,
\begin{align*}
 0<g\le1-6\sqrt{\alpha\log(1/\alpha)} &\quad\Longrightarrow\quad
     \text{no rival-start endpoint is corrected},\\
 g\ge1+6\sqrt\alpha &\quad\Longrightarrow\quad
     \text{every stable state is corrected}.
\end{align*}
For the lower bracket repeat the shell proof at radius $R=\alpha$. The margin truncation at $(1-g)/2$ costs at most $\sqrt{\alpha/(2\pi)}\alpha^{36/8}$ by Eq.~\eqref{eq:trunc}, while $K(\alpha)=o(1-g)$ uniformly over that range. The positive shell energy separates initial and target neighborhoods. For the upper bracket put $\eta_i=X_{i1}h_i-1$. The empirical mean of $\eta_i^2$ tends to $\alpha$ by Lemma~\ref{lem:emp} and truncation, now using the uniform fourth moment from the exact signed-sum representation. Cauchy--Schwarz in Eq.~\eqref{eq:fixed} gives $(g-1)r\le g\sqrt{\alpha r}+\ep$. Thus $r\le g^2\alpha/(g-1)^2+\ep$, below $1/10$ throughout the upper range for sufficiently small $\alpha$.

\section{Shared input and a finite-array trapping test}\label{sec:finite}
\subsection*{How source sharing enters the fluctuations}
Let $a_{i\mu}=d^{-1}\sum_{j\in S_i}Y_{j1}Y_{j\mu}$, $V_i=\sum_{\mu=2}^P a_{i\mu}^2$ and $\bar V=n^{-1}\sum_i V_i$. Here $V_i$ is the target cue-noise variance conditional on the input bank, with the gain removed. For any prescribed menus of size $d$, put $\ell_{it}=|S_i\cap S_t|$. At every array size the overlap geometry determines the variance via
\[
 \E\bar V=\frac{P-1}{d},\qquad
 \frac{\mathrm{Var}(\bar V)}{(\E\bar V)^2}=
 \frac{2}{(P-1)n^2d^2}\sum_{i,t}\ell_{it}(\ell_{it}-1).
\]
To see this, expand the square of the sum of signs on a menu into $d$ plus twice the sum over unordered pairs. Two expanded squares have covariance $4\binom{\ell_{it}}{2}$ before division by $d^4$, because only an identical pair in both menus has nonzero expectation. The $P-1$ gauged input columns are independent.

\begin{certificate}
For a fixed realization, let $z$ be the start and order the aligned fields $\lambda_i=z_i[(Jz)_i+g h_i]$ as $\lambda_{(1)}\le\dots\le \lambda_{(n)}$. If an integer $1\le m\le n$ satisfies
\[
 C_m:=\sum_{j=1}^{m}\lambda_{(j)}-\frac{P m^2}{n}>0,
\]
every legal one-site trajectory from $z$ stays at distance less than $m$. Each state on the shell of radius $m$ lies at least $2C_m$ above $H(z)$.
\end{certificate}
\begin{proof}
Write $u_i=z_i\mathbf1_F(i)$ for a flipped set $F$ of size $m$. The exact energy increment divided by two is $\sum_{i\in F}\lambda_i-\|X^\top u\|^2/n$. Each of the $P$ entries of $X^\top u$ has magnitude at most $m$. The sorted sum gives the minimum of the first term over all such $F$. Every one-site path leaving the ball must traverse this shell, and every legal flip lowers the energy.
\end{proof}

\section{Scope of the Lean proofs}\label{app:formal}
We fix the cue menus independently of the patterns and give every pair of binary pattern matrices $X,Y$ equal weight. For each family in Sec.~\ref{sec:model}, the exceptional event consists of the pattern draws for which at least one admissible state violates the site estimate. Under the fan-in and load limits of that section, Lean derives the empirical Gaussian cue law and the recurrent spectral bounds from this finite disorder model. The proof of \texttt{terminal\_theorem} uses these estimates to establish the ordered limits in Theorem~\ref{th:sites}, the energy barrier for a rival start and the localization of all one-flip stable states at strong gain.

Under the replacement hypotheses of Theorems~\ref{th:route} and~\ref{th:allocation}, \texttt{routing\_theorem} gives the limiting fraction of shared defects, while \texttt{allocation\_theorem} combines the budget classes and proves the condition for equality in Eq.~\eqref{eq:budget}. Lean assigns $D=0$ and Sec.~\ref{sec:model} assigns $D=1$ when both defect sets are empty, an event whose probability vanishes by Eq.~\eqref{eq:sites}.

For the comparator, Lean verifies the finite readout identities and the limits for silent errors on both branches. A flag on the rival branch requires at least one copy to depart from $X^2$ at that site, so the verified Hamming triangle inequality bounds the flag rate by the sum of two vanishing departure densities. The archived audit traces these proofs and their dependencies to the standard Lean axioms of propositional extensionality, classical choice and quotient soundness.

\bibliographystyle{IEEEtran}
\bibliography{ref}

@article{hopfield1982neural,
  author = {Hopfield, John J.},
  title = {{Neural networks and physical systems with emergent collective computational abilities}},
  journal = {Proceedings of the National Academy of Sciences},
  volume = {79},
  number = {8},
  pages = {2554--2558},
  year = {1982},
  doi = {10.1073/pnas.79.8.2554}
}

@article{komlos1988convergence,
  author = {Koml{\'o}s, J{\'a}nos and Paturi, Ramamohan},
  title = {{Convergence results in an associative memory model}},
  journal = {Neural Networks},
  volume = {1},
  number = {3},
  pages = {239--250},
  year = {1988},
  publisher = {Elsevier},
  doi = {10.1016/0893-6080(88)90029-9}
}

@article{bovier1997retrieval,
  author = {Bovier, Anton and Gayrard, V{\'e}ronique},
  title = {{The retrieval phase of the Hopfield model: a rigorous analysis of the overlap distribution}},
  journal = {Probability Theory and Related Fields},
  volume = {107},
  number = {1},
  pages = {61--98},
  year = {1997},
  publisher = {Springer},
  doi = {10.1007/s004400050077}
}

@article{blumel2026redundancy,
  author = {Bl{\"{u}}mel, Mark and Schneider, Andreas C. and Neuhaus, Valentin and Ehrlich, David A. and Graetz, Marcel and Wibral, Michael and Makkeh, Abdullah and Priesemann, Viola},
  title = {{Redundancy maximization as a principle of associative memory learning in Hopfield networks}},
  journal = {Nature Communications},
  volume = {17},
  number = {1},
  pages = {11499},
  year = {2026},
  publisher = {Nature Publishing Group UK, London},
  doi = {10.1038/s41467-026-78777-2}
}

@article{coolen1996feed,
  author = {Coolen, A. C. C. and Viana, L.},
  title = {{Feed-forward chains of recurrent attractor neural networks near saturation}},
  journal = {Journal of Physics A: Mathematical and General},
  volume = {29},
  number = {24},
  pages = {7855--7866},
  year = {1996},
  doi = {10.1088/0305-4470/29/24/011}
}

@article{dubreuil2016storing,
  author = {Dubreuil, Alexis M. and Brunel, Nicolas},
  title = {{Storing structured sparse memories in a multi-modular cortical network model}},
  journal = {Journal of Computational Neuroscience},
  volume = {40},
  number = {2},
  pages = {157--175},
  year = {2016},
  publisher = {Springer},
  doi = {10.1007/s10827-016-0590-z}
}

@article{jackson2013recall,
  author = {Jackson, Meyer B.},
  title = {{Recall of spatial patterns stored in a hippocampal slice by long-term potentiation}},
  journal = {Journal of Neurophysiology},
  volume = {110},
  number = {11},
  pages = {2511--2519},
  year = {2013},
  publisher = {American Physiological Society, Bethesda, MD},
  doi = {10.1152/jn.00533.2013}
}

@article{li2024mechanisms,
  author = {Li, Yiding and Briguglio, John J. and Romani, Sandro and Magee, Jeffrey C.},
  title = {{Mechanisms of memory-supporting neuronal dynamics in hippocampal area CA3}},
  journal = {Cell},
  volume = {187},
  number = {24},
  pages = {6804--6819.e21},
  year = {2024},
  publisher = {Elsevier},
  doi = {10.1016/j.cell.2024.09.041}
}

@article{davies2018loihi,
  author = {Davies, Mike and Srinivasa, Narayan and Lin, Tsung-Han and Chinya, Gautham and Cao, Yongqiang and Choday, Sri Harsha and Dimou, Georgios and Joshi, Prasad and Imam, Nabil and Jain, Shweta and Liao, Yuyun and Lin, Chit-Kwan and Lines, Andrew and Liu, Ruokun and Mathaikutty, Deepak and McCoy, Steven and Paul, Arnab and Tse, Jonathan and Venkataramanan, Guruguhanathan and Weng, Yi-Hsin and Wild, Andreas and Yang, Yoonseok and Wang, Hong},
  title = {{Loihi: A neuromorphic manycore processor with on-chip learning}},
  journal = {IEEE Micro},
  volume = {38},
  number = {1},
  pages = {82--99},
  year = {2018},
  publisher = {IEEE},
  doi = {10.1109/MM.2018.112130359}
}

@article{hu2015associative,
  author = {Hu, S. G. and Liu, Y. and Liu, Z. and Chen, T. P. and Wang, J. J. and Yu, Q. and Deng, L. J. and Yin, Y. and Hosaka, Sumio},
  title = {{Associative memory realized by a reconfigurable memristive Hopfield neural network}},
  journal = {Nature Communications},
  volume = {6},
  number = {1},
  pages = {7522},
  year = {2015},
  publisher = {Nature Publishing Group UK, London},
  doi = {10.1038/ncomms8522}
}

@article{he2026hardware,
  author = {He, Chengping and Jiang, Mingrui and Shan, Keyi and Yang, Szu-Hao and Li, Zefan and Wang, Shengbo and Pedretti, Giacomo and Ignowski, Jim and Li, Can},
  title = {{A hardware-adaptive learning algorithm for superlinear-capacity associative memory on memristor crossbars}},
  journal = {Nature Communications},
  volume = {17},
  number = {1},
  pages = {3096},
  year = {2026},
  publisher = {Nature Publishing Group UK, London},
  doi = {10.1038/s41467-026-69958-0}
}

@article{zhang2024bionic,
  author = {Zhang, Shaohua and Zhang, Hongli and Wang, Cong and Lin, Hairong},
  title = {{Bionic modeling and dynamics analysis of heterogeneous brain regions connected by memristive synaptic crosstalk}},
  journal = {Chaos, Solitons \& Fractals},
  volume = {179},
  pages = {114459},
  year = {2024},
  publisher = {Elsevier},
  doi = {10.1016/j.chaos.2024.114459}
}

@article{wu2026multi,
  author = {Wu, Xiangcong and Gao, Suo and Erkan, U{\u{g}}ur and Toktas, Abdurrahim and Iu, Herbert Ho-Ching and Mou, Jun},
  title = {{Multi-structural attractor generation and FPGA implementation of reconfigurable memristor-based dual-pathway Hopfield neural networks}},
  journal = {Chaos, Solitons \& Fractals},
  volume = {211},
  pages = {118823},
  year = {2026},
  publisher = {Elsevier},
  doi = {10.1016/j.chaos.2026.118823}
}

@article{husler1989maxima,
  author = {H{\"u}sler, J{\"u}rg and Reiss, Rolf-Dieter},
  title = {{Maxima of normal random vectors: between independence and complete dependence}},
  journal = {Statistics \& Probability Letters},
  volume = {7},
  number = {4},
  pages = {283--286},
  year = {1989},
  publisher = {Elsevier},
  doi = {10.1016/0167-7152(89)90106-5}
}

@article{agliari2025generalized,
  author = {Agliari, Elena and Alessandrelli, Andrea and Barra, Adriano and Centonze, Martino Salomone and Ricci-Tersenghi, Federico},
  title = {{Generalized hetero-associative neural networks}},
  journal = {Journal of Statistical Mechanics: Theory and Experiment},
  volume = {2025},
  number = {1},
  pages = {013302},
  year = {2025},
  publisher = {IOP Publishing},
  doi = {10.1088/1742-5468/ada918}
}

@article{agliari2025networks,
  author = {Agliari, Elena and Alessandrelli, Andrea and Barra, Adriano and Centonze, Martino and Ricci-Tersenghi, Federico},
  title = {{Networks of Hebbian networks: more is different}},
  journal = {Neural Networks},
  volume = {194},
  pages = {108181},
  year = {2026},
  publisher = {Elsevier},
  doi = {10.1016/j.neunet.2025.108181}
}

@article{sobral2006parallel,
  author = {Sobral, Jr., G. A. and Vieira, V. M. and Lyra, M. L. and da Silva, C. R.},
  title = {{Parallel and orthogonal stimulus in ultradiluted neural networks}},
  journal = {Physical Review E},
  volume = {74},
  number = {4},
  pages = {046117},
  year = {2006},
  publisher = {APS},
  doi = {10.1103/physreve.74.046117}
}

@article{betteti2025input,
  author = {Betteti, Simone and Baggio, Giacomo and Bullo, Francesco and Zampieri, Sandro},
  title = {{Input-driven dynamics for robust memory retrieval in Hopfield networks}},
  journal = {Science Advances},
  volume = {11},
  number = {17},
  pages = {eadu6991},
  year = {2025},
  publisher = {American Association for the Advancement of Science},
  doi = {10.1126/sciadv.adu6991}
}

@article{podlaski2025high,
  author = {Podlaski, William F. and Agnes, Everton J. and Vogels, Tim P.},
  title = {{High capacity and dynamic accessibility in associative memory networks with context-dependent neuronal and synaptic gating}},
  journal = {Physical Review X},
  volume = {15},
  number = {1},
  pages = {011057},
  year = {2025},
  publisher = {APS},
  doi = {10.1103/physrevx.15.011057}
}

@article{hashorva2016higher,
  author = {Hashorva, Enkelejd and Peng, Zuoxiang and Weng, Zhichao},
  title = {{Higher-order expansions of distributions of maxima in a H{\"{u}}sler-Reiss model}},
  journal = {Methodology and Computing in Applied Probability},
  volume = {18},
  number = {1},
  pages = {181--196},
  year = {2016},
  publisher = {Springer},
  doi = {10.1007/s11009-014-9407-6}
}

@article{alava1998chaos,
  author = {Alava, Mikko and Rieger, Heiko},
  title = {{Chaos in the random field Ising model}},
  journal = {Physical Review E},
  volume = {58},
  number = {4},
  pages = {4284--4287},
  year = {1998},
  publisher = {APS},
  doi = {10.1103/physreve.58.4284}
}

@article{acker2019stable,
  author = {Acker, Daniel and Paradis, Suzanne and Miller, Paul},
  title = {{Stable memory and computation in randomly rewiring neural networks}},
  journal = {Journal of Neurophysiology},
  volume = {122},
  number = {1},
  pages = {66--80},
  year = {2019},
  publisher = {American Physiological Society, Bethesda, MD},
  doi = {10.1152/jn.00534.2018}
}

@article{devalle2025representational,
  author = {Devalle, Federico and Zou, Licheng and Cecchini, Gloria and Roxin, Alex},
  title = {{Representational drift as the consequence of ongoing memory storage}},
  journal = {Scientific Reports},
  volume = {15},
  number = {1},
  pages = {27746},
  year = {2025},
  publisher = {Nature Publishing Group UK, London},
  doi = {10.1038/s41598-025-11102-x}
}

@article{goto2026neuromodulation,
  author = {Goto, Daiki and Lopez Rios, Hector Manuel and Scholz, Monika and Vaikuntanathan, Suriyanarayanan},
  title = {{Neuromodulation-inspired gated associative memory networks: extended memory retrieval and emergent multistability}},
  journal = {Proceedings of the National Academy of Sciences},
  volume = {123},
  number = {44},
  pages = {e2607559123},
  year = {2026},
  publisher = {National Academy of Sciences},
  doi = {10.1073/pnas.2607559123}
}

@article{benedetti2026paradoxical,
  author = {Benedetti, Marco and Brunel, Nicolas and Marinari, Enzo and Pereira-Obilinovic, Ulises},
  title = {{Paradoxical increase of capacity due to spurious overlaps in attractor networks}},
  journal = {Physical Review Letters},
  volume = {137},
  number = {8},
  pages = {088401},
  year = {2026},
  publisher = {APS},
  doi = {10.1103/wjsd-xzlq}
}

@article{clark2026transient,
  author = {Clark, David G.},
  title = {{Transient dynamics of associative memory models}},
  journal = {Physical Review E},
  volume = {113},
  number = {5},
  pages = {054301},
  year = {2026},
  publisher = {APS},
  doi = {10.1103/42y2-bsh1}
}

@article{klinshov2022rate,
  author = {Klinshov, Vladimir V. and Kovalchuk, Andrey V. and Franovi{\'{c}}, Igor and Perc, Matja{\v{z}} and Svetec, Milan},
  title = {{Rate chaos and memory lifetime in spiking neural networks}},
  journal = {Chaos, Solitons \& Fractals},
  volume = {158},
  pages = {112011},
  year = {2022},
  publisher = {Elsevier},
  doi = {10.1016/j.chaos.2022.112011}
}

@article{agliari2024spectral,
  author = {Agliari, Elena and Fachechi, Alberto and Luongo, Domenico},
  title = {{A spectral approach to Hebbian-like neural networks}},
  journal = {Applied Mathematics and Computation},
  volume = {474},
  pages = {128689},
  year = {2024},
  publisher = {Elsevier},
  doi = {10.1016/j.amc.2024.128689}
}
\end{document}